# KAN Tables for Firmware: When to Replace Lookup Tables of Physics Models

Stanislav Yankovskiy
Independent researcher · yankowsky.stas@yandex.ru

**Abstract.** Firmware often evaluates physics models through multidimensional lookup tables, whose size grows exponentially with the number of inputs. We study Kolmogorov–Arnold networks stored as int16 tables with linear interpolation (KAN tables) as a replacement, and compare them at equal memory with uniform and anisotropic grids, CP-decomposed tables, GA2M, sparse grids and MLPs. On 12 noise-free physics models from six domains and three splits of the data, KAN tables with five or more inputs, at the tested budgets of 32 and 128 KB, are 1.6–4.1× more accurate than the grids, CP and GA2M tables of the same size on at least 7 of 8 models. A fitted, dimension-adaptive sparse grid is more accurate still on 4–6 of the 8 at 128 KB, depending on the split, and on 3 at 32 KB, but slower: against the KAN tables chosen at 16 and 32 KB on one split, the fastest sparse grid with no larger error takes 11–24× as long on a Cortex-A53, 4.6–26× on a Cortex-A7, an ESP32 and a Cortex-M4, and 3.3–6.6× against KAN tables on a scalar Cortex-A53 kernel; on two models none reaches that error. Timed against MLPs on the faster of our and vendor kernels, KAN tables reach the error of the most accurate MLP 21–56× faster on a Cortex-A53, 33–105× faster on an ESP32 and 38–123× faster on a Cortex-M4. With four or fewer inputs, at 4 KB, or on noisy measured data we find no consistent advantage.

## 1. Introduction

Kolmogorov–Arnold networks (KANs) [1] replace the fixed activations of an MLP with learned functions of one variable on every edge. They are proposed as an alternative to MLPs, but where that alternative pays off is still unsettled, and on embedded hardware the published measurements point in opposite directions. On a scalar RISC-V core, KANs evaluated as B-splines run 8–13.5× slower than MLPs of comparable accuracy [2]. Compiled into lookup tables, the same kind of network runs about 12× faster than its spline form [3] and serves real-time traffic classification on CPU-only gateways [4]. The two results measure different implementations against different baselines, and neither compares a KAN with the representation that embedded code already uses for the same job.

That representation is the lookup table. Firmware evaluates physics models through multidimensional tables: module power in photovoltaic inverters, tyre forces in vehicle dynamics control, the compressibility of natural gas in flow computers, air density on small satellites. A grid over $d$ inputs with $n$ points per axis stores $n^d$ values, so such tables either stay coarse or stay below three or four inputs. A KAN stored as tables is the same kind of object with a different memory law: each edge is a one-dimensional table read with linear interpolation, so a network with one hidden layer of width $W$ stores $(d + 1)W$ tables, linear in $d$ at a fixed width. We ask when these KAN tables are the better choice.

We compared KAN tables with MLPs, gradient-boosted trees and polynomials on symbolic formulas and on measured battery data, and then with the table maps engineers deploy on 12 noise-free physics models (Table 1). Against grids, CP and GA2M tables, KAN tables win with five or more inputs from 16 KB on. Sparse grids, the standard remedy for the $n^d$ cost in numerical approximation, changed this conclusion in a registered follow-up: at 128 KB they are the most accurate table on most models, and on every board we timed the KAN table is faster at a given error. Which representation to use therefore depends on the limiting constraint. Try a low-degree polynomial first. Where latency is the constraint, use an anisotropic grid with four or fewer inputs, a KAN table with five or more inputs and 16 KB or more, and a CP-decomposed table at 4 KB. Where memory is the constraint and a call may take several times longer, use a sparse grid.

Our contributions are:

- **A deployment recipe** for KAN tables: 64–256 int16 entries per edge, linear interpolation with an 8-bit fraction and a 5 % margin on hidden-layer ranges, which keeps the table within 1.16× of the error of its fp32 model (Section 3).
- **A comparison at equal memory** with uniform and anisotropic grids, CP decompositions, GA2M tables and sparse grids, and with int8 and fp32 MLPs timed with their real activations and with vendor kernels on a Cortex-A53, a Cortex-A7, an ESP32 and a Cortex-M4 (Section 5). With five or more inputs and 32–128 KB, KAN tables are more accurate than the grids, CP and GA2M tables on 7 of 8 models. A fitted sparse grid is often more accurate still, but on every board and kernel it takes at least three times as long to reach the KAN table's error, and the most accurate MLP at least twenty times as long.
- **A selection rule tested by prediction**: registered before training, it predicted the outcome against grids, CP and GA2M tables on 6 of 7 held-out tasks, and every verdict held on two further splits of the data (Section 6). A registered follow-up with sparse grids falsified its accuracy claim: the KAN table then won both cells on only 2 of the 8 models with five or more inputs (Section 5.2).
- **The boundaries**: KAN tables show no consistent advantage on noisy measured data, with four or fewer inputs, at 4

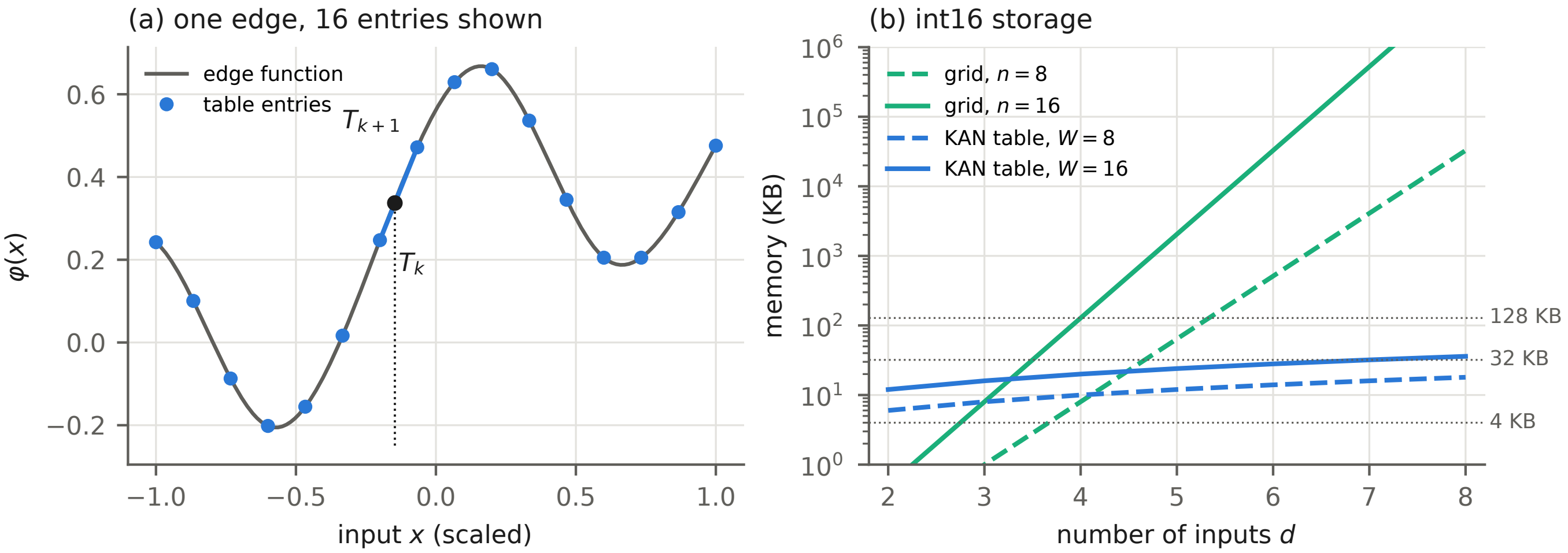

Figure 1: (a) An edge function of the trained form, with fixed coefficients, and its table: an input between two entries is interpolated linearly. The experiments use 16 to 256 entries. (b) Memory of a uniform grid with $n$ points per axis and of a KAN table $[d, W, 1]$ with 128 entries per edge; dotted: the 4, 32 and 128 KB budgets.

KB, when the target is close to a polynomial, or in accuracy per byte against sparse grids (Section 7).

## 2. Related work

**KANs and MLPs.** Liu et al. introduced KANs as networks of learned univariate functions [1]. When parameters and operations are matched, KANs beat MLPs mainly on symbolic formulas, and the advantage comes largely from the B-spline basis [5]; [6] reviews the practice of training them.

**KANs as tables.** Because every edge is a function of one variable, a trained KAN can be tabulated. LUT-KAN compiles edges into per-segment tables with 8-bit quantization and linear interpolation, about 12× faster than B-spline evaluation on a CPU [3], and uses them for intrusion detection on IoT gateways [4]. KANELÉ maps KANs onto the lookup tables of FPGAs [7], KANtize quantizes B-spline tables to two or three bits [8], and lmKAN replaces univariate edges with two-dimensional lookup functions [9]. Other work counts the multiplications and bit operations of KAN variants [10] or builds analog in-memory accelerators for them [11]. On a scalar RISC-V core, spline KANs run 4.7–14.5× slower than parameter-matched MLPs [2]. These studies compare KAN implementations with each other or with MLPs; none compares KAN tables with the tables firmware already stores. Our tables are plain int16 with linear interpolation, and we claim no new kernel or bit width: the contribution is the comparison, at equal memory and on four embedded boards, with those maps and with MLPs on vendor kernels.

**Tables and surrogates.** Embedded controllers store physics as multidimensional tables with multilinear interpolation. A CP decomposition writes such a table as a sum of products of one-dimensional tables [12], and GA2M models add one-dimensional and pairwise terms [13]; both are natural compressed competitors. Sparse grids keep, of a grid's hierarchical increments, those that matter for smooth functions, and cut its $n^d$ points to about $n(\log n)^{d-1}$ [14]; they can be refined by dimension [15] and fitted to data [16]. Where tables are too large, neural surrogates replace the physics model, as thermoNET does for thermospheric density [17].

## 3. Method

### *3.1. KAN tables*

A KAN layer maps $x \in \mathbb{R}^m$ to $y_j = \sum_i \varphi_{ji}(x_i)$, where each edge function is $\varphi(x) = w_b \, \mathrm{SiLU}(x) + w_s \sum_k c_k B_k(x)$ with cubic B-splines $B_k$ on $G$ intervals of $[-1, 1]$. The implementation follows efficient-kan [18] and matches it in parameters, outputs and gradients. We use one hidden layer, $[d, W, 1]$ with $W$ from 4 to 32 and $G \in \{10, 20\}$, or two, $[d, W, W, 1]$ with $G = 5$.

After training, each edge function is sampled at $Q$ evenly spaced points over the range of its input. For the first layer this range is the scaled input range $[-1, 1]$. For later layers it is the range the hidden value takes on the training set, widened by 5 % on each side for tables of 64 points or more: without the margin, the few test inputs that leave the training range are clipped by the table. The samples are stored as int16 with one scale per output node. At inference the kernel computes $t = \frac{x-l}{h-l} \cdot (Q - 1)$, clamps it to the table, splits it into an index $k$ and an 8-bit fraction $f$, and returns $(T_k(256 - f) + T_{k+1} f)/256$; the outputs of a layer are sums over its edges. An edge therefore costs two table reads and two multiply-adds. We use $Q \in \{16, 64, 128, 256\}$ and, for comparison, tables that return the nearest entry. With the margin, a 256-point table stays within 1.16× of the error of its fp32 model on the symbolic formulas of Section B. Figure 1 shows one edge and how the memory of such tables grows with the number of inputs, against a grid's.

Every network is trained with Adam and a cosine schedule for 30 000 steps of 64 samples, with learning rates $10^{-3}$, $3 \cdot 10^{-3}$ and $10^{-2}$ and seeds 0 and 1. The state with the lowest validation error, checked every 250 steps, is kept, and the learning rate of each deployed variant is chosen on validation error.

### *3.2. Baselines as engineers deploy them*

The rivals are the tables that firmware stores and the models that could replace them.

- **Uniform grid**: $n$ points per axis, multilinear interpolation, int16 values. The values are either fitted by least squares with a second-difference penalty, as calibration tools do, or filled with the simulator’s output at the nodes.
- **Anisotropic grid**: the same with $n_a$ points on axis $a$, placed by the curvature of the model. The interpolation error is about $\sum_a C_a h_a^2/8$, where $C_a$ is the root-mean-square second derivative along axis $a$ and $h_a$ the node spacing. Starting from two points per axis, we add a point to the axis with the largest error reduction per unit of log size until the table fills the budget. An engineer with a simulator can do the same.
- **CP-decomposed table**: $f(x) \approx \sum_{r=1}^{R} \prod_a g_{ra}(x_a)$ with rank $R \leq 16$ and one-dimensional tables of 16 to 64 entries [12], trained like the KAN.
- **GA2M table**: one-dimensional tables plus a two-dimensional table for every pair of inputs [13].
- **Sparse grid** [14]: piecewise-linear hierarchical functions on the input box, regular or dimension-adaptive [15], with or without boundary nodes (the modified linear basis of [19]), int16 surpluses with one scale per level vector. The surpluses interpolate the simulator at the nodes, or are fitted to the training set by least squares pulled towards the interpolant [16]. Regular grids of every level up to 128 KB; adaptive grids with benefit weight $w \in \{0.5, 0.9, 0.99\}$, refined to 128 KB and cut at every budget from 4 KB; fits by LSQR, 1000 iterations, with the pull $\lambda \in \{10^{-6}, 10^{-4}, 10^{-2}, 1\}$ chosen on validation, in the modified basis only. Added in a registered follow-up (Section 5.2).
- **MLPs**: one to three hidden layers of 16 to 128 units with ReLU, SiLU or tanh, deployed in fp32 or in int8 with per-channel weights. The int8 SiLU and tanh use an activation table, as in TensorFlow Lite Micro; the fp32 ones use a vectorized polynomial exponential. Every MLP is timed twice, with our kernels and with vendor kernels (XNNPACK on the Cortex-A cores, with its operators set up on every call or once; esp-dsp and ESP-NN on the ESP32; CMSIS-DSP and CMSIS-NN on the Cortex-M4), and keeps the fastest time.
- **Gradient-boosted trees** of 25 to 800 trees and **polynomial ridge regression** of degree 1 to 6.

The size of every model is the number of bytes of model data its C kernel stores: tables, weights and their scales. Code, stack, temporary buffers and the workspace of vendor libraries are not counted. The KAN tables and the grid, CP and GA2M tables run on our kernels, written in C with NEON paths on ARM; the sparse grids on two plain C kernels, keeping the faster time; the MLPs on ours and on the vendor libraries. Every implementation was checked against its reference model on the host and on the boards.

### *3.3. Protocol*

Each physics model is sampled at 60 000 points uniformly in a box of inputs, and the points are divided into five groups. Split $f$ tests on group $f$, validates on group $f + 1$ and trains on the remaining 36 000 points. Inputs are scaled to $[-1, 1]$ by their training range and the target is standardized. For each family and each memory budget of 4, 32 and 128 KB we take the model with the lowest validation error that fits the budget and compare test errors. The KAN table wins a cell when its RMSE is at most 0.8 times that of the rival.

The hypotheses, criteria and decisions of every study were recorded before it ran; the registration texts and the metadata of every run are in the code repository, and the deviations are listed in Section C. The studies used split 0. A final registered study repeated the three physics-map studies on splits 1 and 2, and we report the mean and range over the three splits; in that repetition the MLPs were limited to the four most accurate shapes of split 0 and trees were not trained.

Latency is the median of single calls on a Cortex-A53 at 1.416 GHz (Orange Pi Zero 3), a Cortex-A7 (Luckfox Pico), an ESP32 at 240 MHz and a Cortex-M4F at 84 MHz (STM32F411); on the two microcontrollers the model is in flash or copied to internal RAM. The ARM binaries are static builds with `-O2 -ffp-contract=off`, except the sparse-grid benchmark, built with `-O3` (its first Cortex-A53 run with `-O2`; each grid keeps its faster time); on the microcontrollers the sparse-grid code is built with `-O3`.

## 4. Physics models

Table 1 lists the twelve models. All are deterministic simulators pinned in the software environment: pvlib [20], the Pacejka tyre model of CommonRoad [21], [22], NRL MSIS 2.1 [23], [24], Cantera with GRI-Mech 3.0 [25], [26], GERG-2008 in CoolProp [27], [28] and IGRF-14 [29]. The input boxes cover the operating range of each model and include physically extreme combinations. The models msis_d3 to msis_d6 fix all but the first $d$ inputs of msis7 at the centre of its box, so the number of inputs changes while the physics stays the same.

## 5. Results

### *5.1. Accuracy at equal memory*

Table 2 compares the best KAN table with the best grid, CP or GA2M table of the same size, and Figure 2 shows the accuracy–memory curves of four models; sparse grids follow in Section 5.2. With five or more inputs, the KAN table is at least 20 % more accurate at both 32 and 128 KB on 7 / 7 / 8 of the 8 models on splits 0, 1 and 2. The one miss is msis_d5, whose 128 KB cell sits at the threshold, 1.23 [1.19, 1.29]. With four or fewer inputs the KAN table wins both cells on no model and no split, and the anisotropic grid is usually the most accurate

| Model | Domain / source | In | Output | Firmware use |
|---|---|---|---|---|
| pv_mp5 | PV module, pvlib single-diode | 5 | power, W | inverter, monitoring |
| pv_chain6 | PV chain, pvlib | 6 | power, W | inverter, monitoring |
| tyre4 | Pacejka tyre, CommonRoad | 4 | $F_y/F_z$ | ESC, vehicle simulators |
| msis7 | NRL MSIS 2.1 | 7 | $\log_{10} \rho$ | LEO drag |
| flame5 | equilibrium, Cantera GRI-3.0 | 5 | $T_{\text{ad}}$, K | burner control |
| gasz7 | GERG-2008, CoolProp | 7 | $Z$ | gas flow computers |
| ign5 | ignition, Cantera GRI-3.0 | 5 | $\log_{10} \tau$ | knock models |
| igrf4 | IGRF-14, ppigrf | 4 | $\lvert B \rvert$, nT | magnetometer attitude |
| msis_d3–d6 | MSIS 2.1, fewer free inputs | 3–6 | $\log_{10} \rho$ | dimension sweep |

Table 1: The twelve noise-free physics models.

| Model | Inputs | 4 KB | 32 KB | 128 KB |
|---|---|---|---|---|
| air density (MSIS) | 7 | 1.03 [0.96, 1.07] | **1.62 [1.55, 1.70]** | **1.86 [1.79, 1.95]** |
| gas Z (GERG-2008) | 7 | 0.37 [0.35, 0.40] | **2.20 [1.74, 2.47]** | **3.36 [2.72, 3.94]** |
| PV chain | 6 | 0.96 [0.94, 1.02] | **1.87 [1.67, 2.06]** | **2.42 [2.08, 2.63]** |
| MSIS, 6 inputs | 6 | 0.95 [0.94, 0.95] | **1.61 [1.58, 1.63]** | **1.76 [1.59, 1.87]** |
| PV module power | 5 | 0.59 [0.48, 0.68] | **2.85 [2.66, 3.08]** | **3.36 [2.33, 4.11]** |
| flame temperature | 5 | 0.80 [0.76, 0.86] | **3.16 [3.08, 3.27]** | **3.57 [3.50, 3.63]** |
| ignition delay | 5 | 0.93 [0.83, 1.02] | **3.67 [3.42, 3.85]** | **4.13 [3.91, 4.28]** |
| MSIS, 5 inputs | 5 | 0.91 [0.90, 0.94] | **1.63 [1.59, 1.69]** | 1.23 [1.19, 1.29] |
| tyre Fy/Fz | 4 | 0.48 [0.45, 0.52] | 1.21 [1.16, 1.25] | 1.24 [1.17, 1.30] |
| geomagnetic $\lvert$B$\rvert$ | 4 | 0.30 [0.30, 0.31] | 0.81 [0.80, 0.82] | 0.90 [0.89, 0.91] |
| MSIS, 4 inputs | 4 | 0.72 [0.71, 0.72] | **1.30 [1.27, 1.32]** | 0.77 [0.75, 0.78] |
| MSIS, 3 inputs | 3 | 0.36 [0.35, 0.36] | 1.11 [1.04, 1.18] | 0.74 [0.67, 0.83] |

Table 2: Test RMSE of the best table map divided by that of the best KAN table with the same memory: mean [min, max] over three data splits. Bold: the KAN table is at least 20 % more accurate on every split.

table. At 4 KB the KAN table is never 20 % better than the best map; the largest ratio there is 1.07.

The advantage holds for the worst error too. A registered check rebuilt the models chosen on split 0 and measured their largest absolute test error: the KAN table's is the smaller on 8 of the 8 models with five or more inputs at 32 KB and on 8 at 128 KB, and so is its 99.9th percentile on 8 and 8 (Table 8 gives the errors in the output's units). At 16 KB the largest error is the smaller on 7: on PV module power the KAN table's is 3.7 W against 0.85 W for a CP table, although its RMSE is the lower.

The size of the gain depends on the grid it is compared with. Against uniform grids the KAN tables of the two PV models have 11–105× lower error; against anisotropic grids with the same memory the factor falls to 2.2–8.4×. Our first study compared with uniform grids only and overstated the gain in this way.

Between 4 and 32 KB, measured later in the sparse-grid study, the KAN table beats these maps on 4 or 5 of the 8 models at 8 KB and on 7 at 16 KB, on each split; from 16 KB on it does so on at least 7 of 8 at every tested budget.

### *5.2. Sparse grids*

A registered follow-up added sparse grids to the table maps on all 12 models and three splits: regular and dimension-adaptive grids in two bases, cut at every budget, interpolated from the simulator or fitted to the training set (Section 3). A fitted dimension-adaptive sparse grid is the best table map in 48 of the 60 cells from 8 to 128 KB on every split. Of the 8 models with five or more inputs, it is more accurate than the KAN table on 3 at 32 KB and on 4–6 at 128 KB, depending on the split, and on all four with fewer inputs at both budgets. With it among the maps, the KAN table wins both the 32 and the 128 KB cell on 2 / 2 / 2 of the 8 models on splits 0, 1 and 2, pv_chain6 and msis7, where the registration asked for 7 (Table 4). At 32 and 128 KB the sparse grid's error is 0.078–2.8 times the KAN table's on the eight models and 0.045–0.71 times on the four with fewer inputs. Its errors have longer tails: the largest test error of the chosen models is a median 15 times their RMSE for sparse grids and 9.2 for KAN tables, and at 128 KB on split 0 the sparse grid has the lower RMSE on 6 of the 8 models but the smaller largest error on 3 (Table 8). The earlier maps could not use the memory in five to seven dimensions: on PV module power the best of them at 128 KB was a 10 KB CP table. No budget of 8, 16 or 32 KB is one from which the KAN table wins against every table map.

The KAN table is faster. On the Cortex-A53 the sparse grids chosen at 32 and 128 KB take 5.8–50 µs and the KAN tables 1–2 µs. Two further registered tests compared them at equal latency on split 0. The first, on the Cortex-A53, found that at the latency of the KAN table chosen at 32 KB no sparse grid is as accurate, on all eight models (Figure 3). The second repeated the comparison on all four boards, against the KAN tables chosen at 16 and at 32 KB, with the models in flash on the microcontrollers and with a second sparse-grid kernel; each sparse grid takes the faster of the two kernels. On the Cortex-A53 the KAN tables were also timed on a scalar kernel, without NEON. On every board and kernel, at both budgets and on all eight models, the most accurate sparse grid that is as fast has the larger error, and the fastest sparse grid that reaches the KAN table’s error takes at least three times as long (Table 3); on pv_chain6 and msis7 none reaches it. The sparse grids in this comparison are picked by their test error, which a deployment cannot do and which favours them; picked by validation error, as the KAN tables are, they give the same verdicts, the same error ratios and 77 of the 80 time ratios. Without NEON the same KAN tables are 2.5–3.8 times slower and the gap narrows from 11–24 to 3.3–6.6 times. On the Cortex-M4 the KAN tables take 25–107 µs per call and the sparse grids of the same error 160–819 µs: 2.5–11 against 16–82 % of the 1 ms period of a 1 kHz loop.

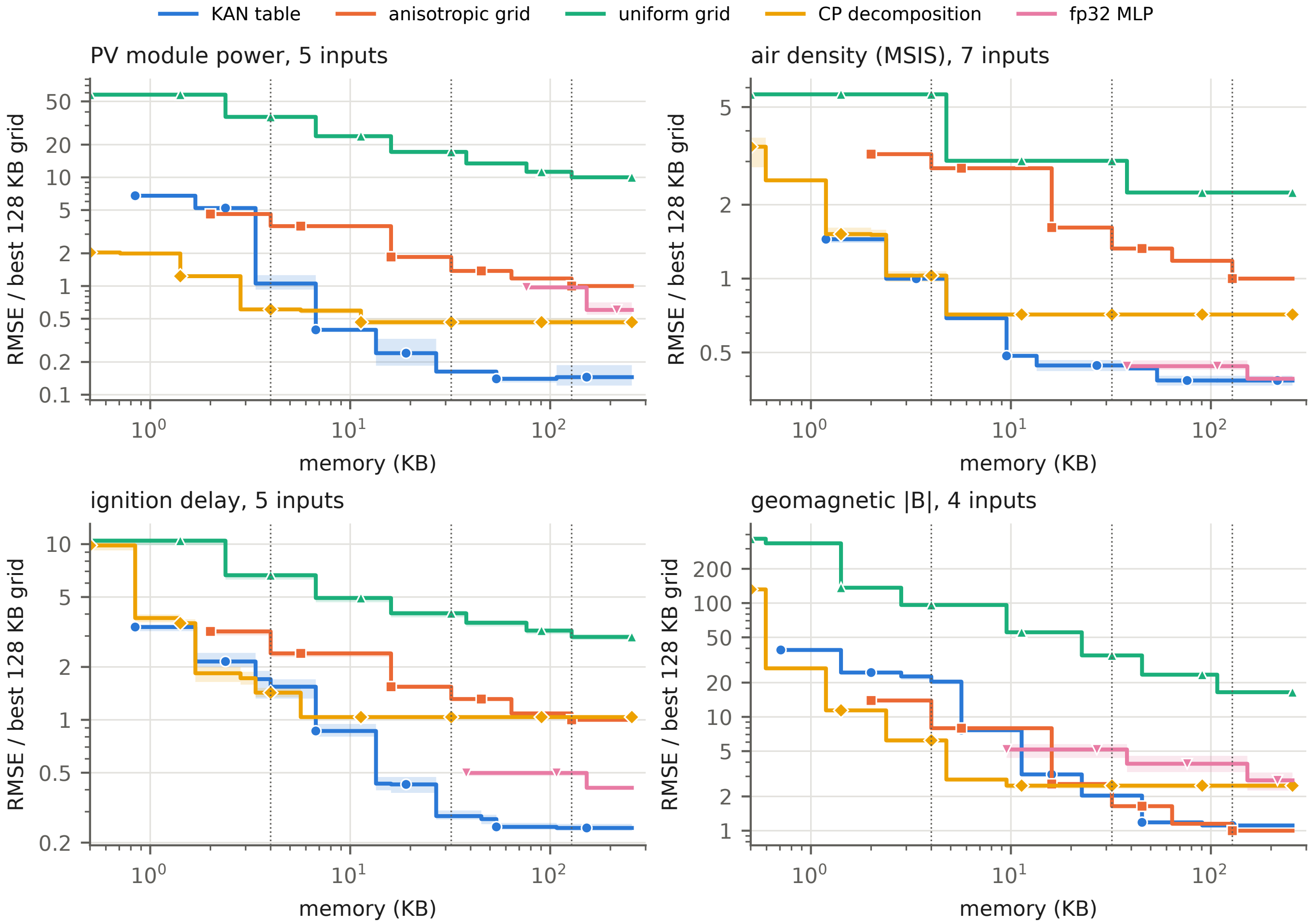

Figure 2: Test RMSE against memory, relative to the best 128 KB anisotropic grid. Lines are means over three data splits, bands their range; the MLP curve covers the four shapes trained on every split. Dotted lines mark the 4, 32 and 128 KB budgets.

The two representations read a similar number of values per call. The KAN tables chosen at 16 and 32 KB read 96–768 table entries, two per edge from adjacent rows. The fastest sparse grids that reach their error read one surplus in each of 153–744 level vectors, whose addresses and weights take 332–2265 one-dimensional basis values. Both sparse-grid kernels are plain C: the first computes the offset of each level vector once at start-up, the second also computes the basis values by repeated doubling and the addresses of 64 level vectors before reading their surpluses. The second was a median 1.05–1.25 times faster, depending on the board.

| Board | KAN (µs) | Time | Error |
| --- | --- | --- | --- |
| Cortex-A53 | 0.62–1.6 | 11–24 | 5.5–576 |
| Cortex-A53, scalar KAN | 1.6–5.8 | 3.3–6.6 | 1.9–103 |
| Cortex-A7 | 1.5–4.4 | 7.7–21 | 5.3–386 |
| ESP32, flash | 9.6–43 | 5.7–26 | 3–289 |
| Cortex-M4, flash | 25–107 | 4.6–10 | 3–205 |

Table 3: Sparse grids against the KAN tables chosen at 16 and 32 KB, split 0: range over the eight models with five or more inputs and both budgets. KAN: latency of the KAN table. Time: how many times longer the fastest sparse grid with no larger error takes (none does on pv_chain6 and msis7). Error: how many times larger the error of the most accurate sparse grid as fast is. On the microcontrollers, sparse grids in the modified basis only.

### 5.3. Number of inputs

The MSIS sweep changes the number of free inputs of one model (Figure 4). The ratio of the best table map to the KAN table at 128 KB is 0.67–0.83 with three or four inputs, 1.19–1.29 with five and 1.59–1.95 with six or seven. The rank correlation between the number of inputs and the ratio is 0.90 on every split, exactly the registered threshold, because the ratios for three and four inputs are in the wrong order.

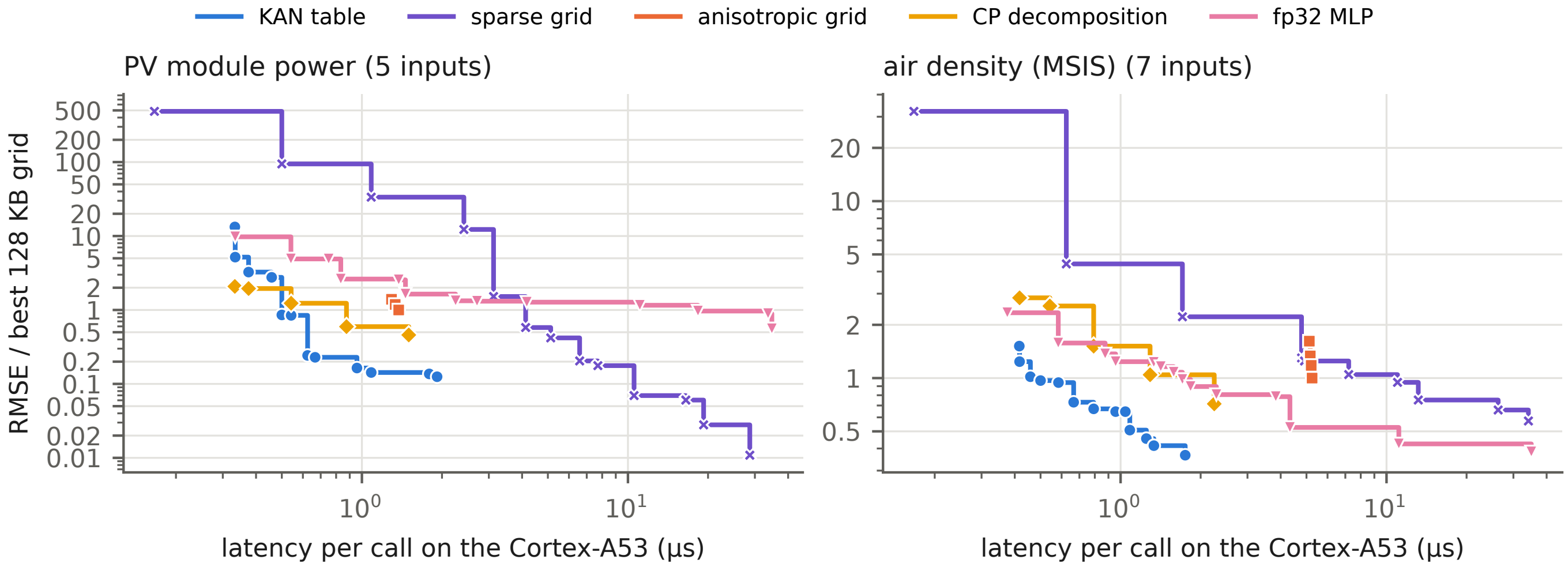

Figure 3: Test RMSE against latency on the Cortex-A53 (split 0), relative to the best 128 KB anisotropic grid: the Pareto fronts. On PV module power the sparse grid reaches the lowest error, after 10 µs; on air density the KAN table is both more accurate and faster.

| Model | In | 32 KB | 128 KB | Time | Error |
|---|---|---|---|---|---|
| air density (MSIS) | 7 | 1.7 | 1.5 | – | 11 |
| gas Z (GERG-2008) | 7 | 0.32 | 0.14 | 15 | 386 |
| PV chain | 6 | 2.8 | 2.1 | – | 43 |
| MSIS, 6 inputs | 6 | 1.3 | 0.96 | 22 | 6.4 |
| PV module power | 5 | 0.40 | 0.08 | 11 | 576 |
| flame temperature | 5 | 0.88 | 0.46 | 11 | 26 |
| ignition delay | 5 | 1.5 | 0.90 | 11 | 29 |
| MSIS, 5 inputs | 5 | 1.2 | 0.40 | 13 | 7.5 |
| tyre Fy/Fz | 4 | 0.28 | 0.11 | – | – |
| geomagnetic $\lvert B \rvert$ | 4 | 0.16 | 0.05 | – | – |
| MSIS, 4 inputs | 4 | 0.71 | 0.26 | – | – |
| MSIS, 3 inputs | 3 | 0.24 | 0.07 | – | – |

Table 4: Sparse grids against KAN tables. 32 and 128 KB: test RMSE of the best sparse grid over that of the best KAN table of the same size, mean of three data splits. On the Cortex-A53, split 0, against the KAN table chosen at 32 KB, each sparse grid on the faster of two kernels: time, how many times longer the fastest sparse grid with no larger error takes (a dash: none reaches it, or not measured); error, how many times larger the error of the most accurate sparse grid as fast is.

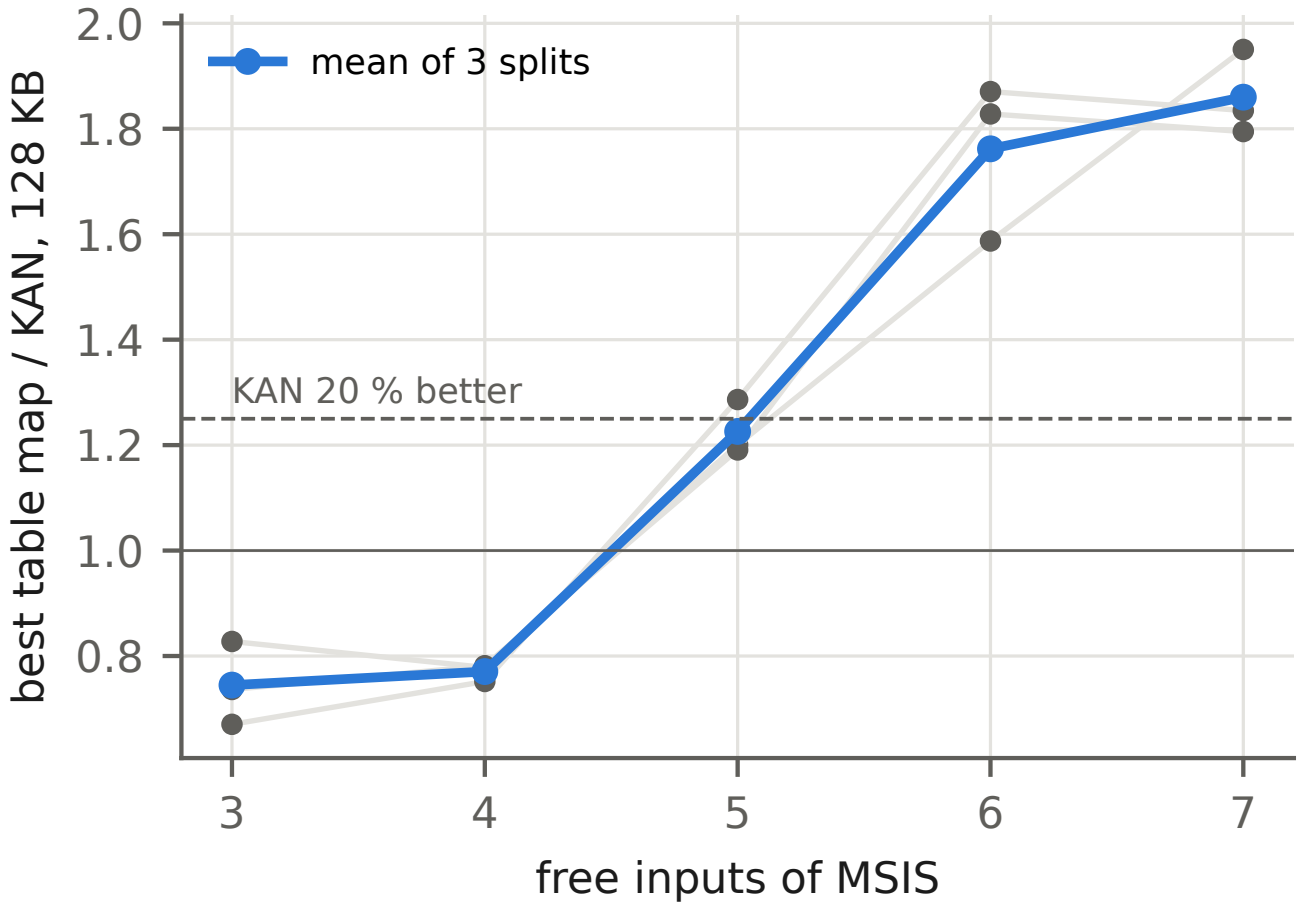

Figure 4: Best table map over KAN table at 128 KB as MSIS gets more free inputs. Grey: each data split; blue: their mean. Above the dashed line the KAN table is at least 20 % more accurate.

### *5.4. Latency against neural networks*

The MLP times below are the faster of our kernels and the vendor kernels, which were faster on most shapes: by a median of 1.3× on the Cortex-A53, 1.8× on the Cortex-A7, 1.2× on the ESP32 and 1.5× on the Cortex-M4. At the error of the most accurate MLP, which is a 133 KB network of three SiLU layers on most models, the fastest KAN table with no larger error is 21–56× faster on the Cortex-A53, 22–73× on the Cortex-A7 and 33–105× on the ESP32 with the model in RAM. With the model in flash the gap grows to 160–648×, because the MLP reads all its weights on every call. The Cortex-M4 keeps the model in flash, as firmware does, behind a flash cache; there the KAN table is 38–123× faster. On msis7 and msis_d6 the KAN table reaches the MLP’s error on two of the three splits only, and these two models are left out of the ranges.

The gap narrows at lower accuracy (Figure 5). At the error of the best 128 KB anisotropic grid, the fastest MLP that reaches it is 2.1–37× slower than the fastest KAN table on the Cortex-A53. On gasz7 and ign5 it is only 2.1× and 2.3× slower. These figures come from split 0, the only split on which the small MLPs were trained.

### *5.5. Memory to reach the best grid*

A designer who accepts the accuracy of the best 128 KB anisotropic grid can ask how much memory each method needs to reach it (Figure 6). KAN tables need 7.2–39× less on the eight models with five or more inputs. CP tables reach it on 5 of the eight, sometimes with less memory than the KAN table. Small fp32 MLPs need less memory than KAN tables on msis7, gasz7 and ign5; on gasz7, for example, they save 76× against 15×. At this moderate accuracy KAN tables also need less memory than sparse grids on 6 of the eight models; the sparse grids win at 32 and 128 KB because their error falls faster with memory. Against grids, CP and GA2M tables, KAN tables win on memory; against sparse grids and MLPs, on latency.

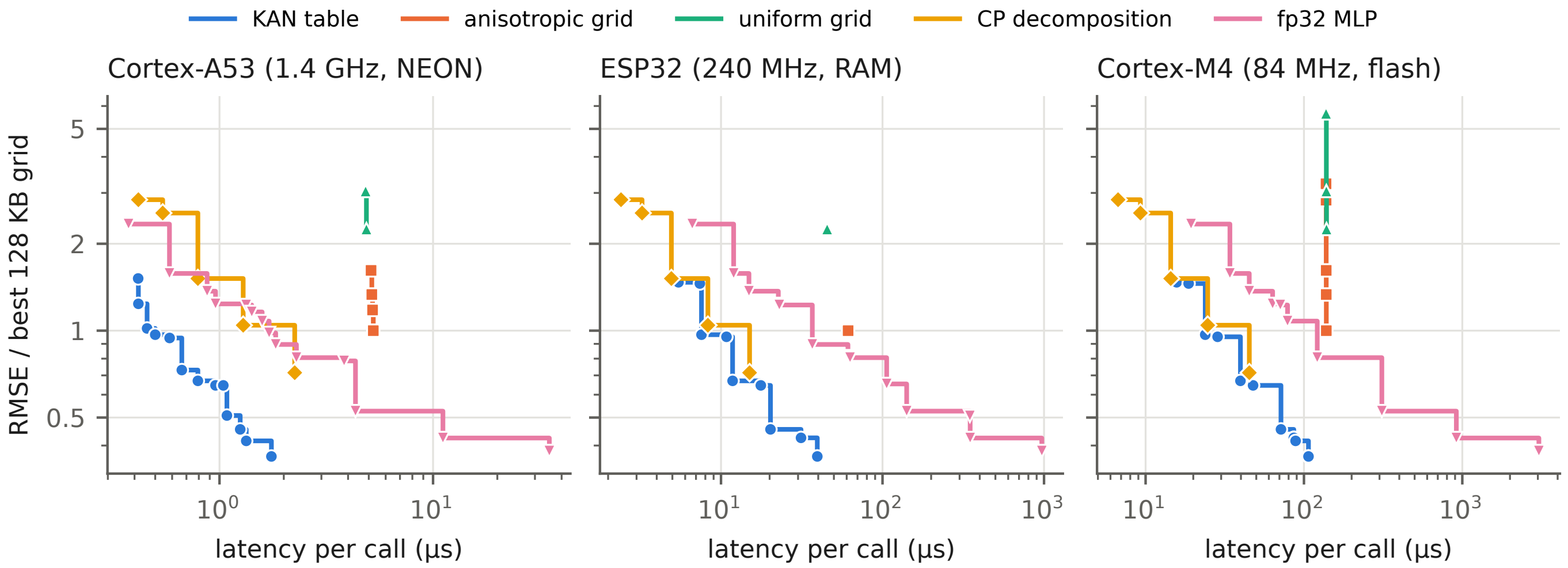

Figure 5: Test RMSE against latency on msis7 (split 0), relative to the best 128 KB anisotropic grid: the Pareto fronts of each family.

## 6. A selection rule, tested by prediction

After the PV and the first physics-map studies we wrote down rule R: for a smooth, noise-free physics model with five or more inputs, a KAN table is at least 20 % more accurate than every table map at 32 KB and at 128 KB; with four or fewer inputs it is not; and at 4 KB it is not 20 % more accurate than a CP table. R fits the five models it was derived from by construction. We then chose seven held-out tasks on both sides of the boundary, three new models and MSIS with three to six free inputs, recorded R’s prediction for each, and only then trained them (Table 5).

Three hypotheses were registered. R predicts the outcome at 32 and 128 KB on at least 6 of the 7 models (H1). At 4 KB the KAN table is not 20 % more accurate than the CP table on at least 6 of 7 (H2). On the MSIS sweep the advantage of the KAN table rises with the number of inputs, with a rank correlation of at least 0.9 (H3). All three held on split 0 and again on splits 1 and 2. R missed only msis_d5, on splits 0 and 1, where the 128 KB cell fell just short of the threshold; on split 2 it predicted all seven models.

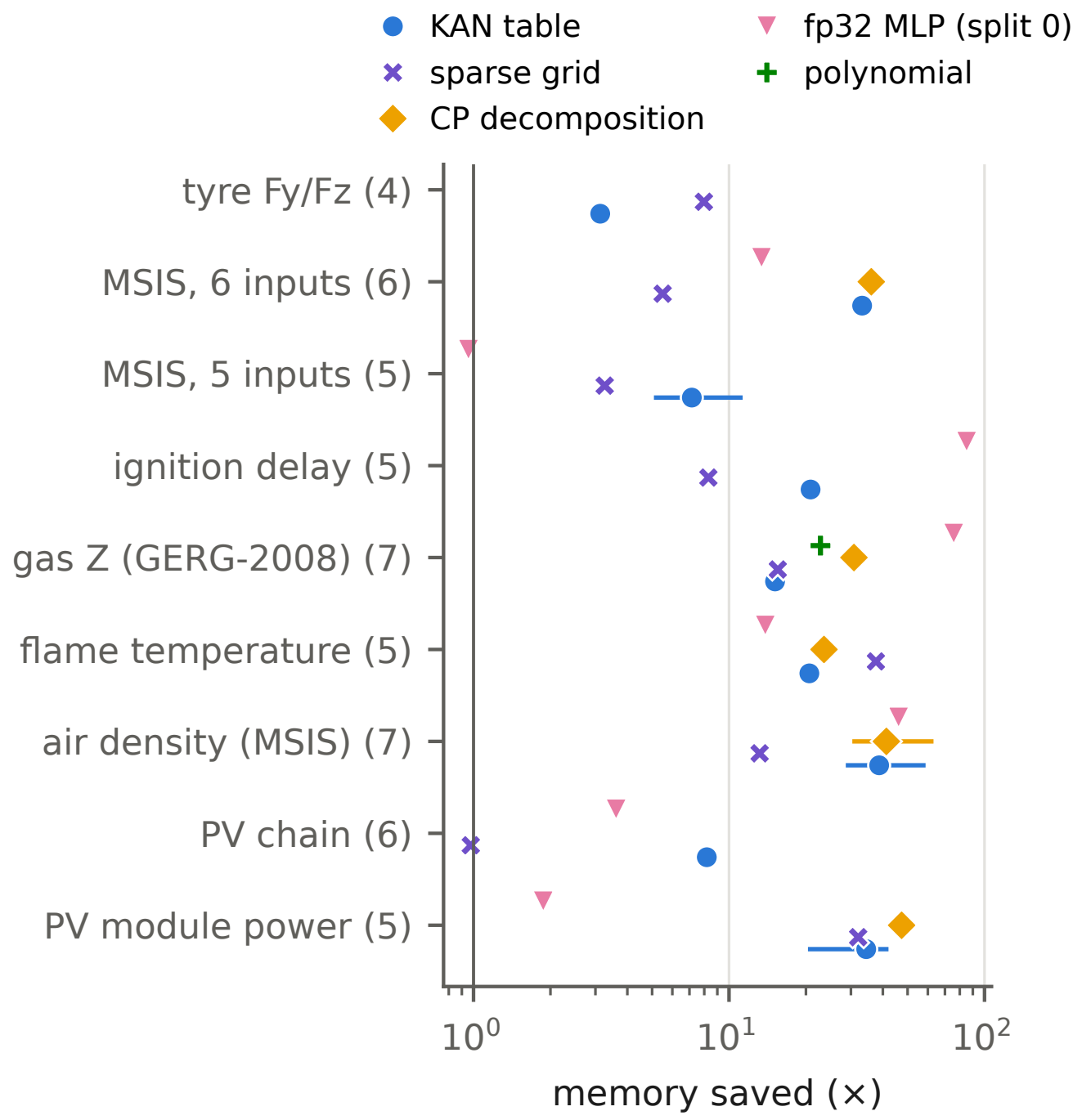

Figure 6: Memory saved against the best 128 KB anisotropic grid at its accuracy: mean and range over three data splits (MLP: split 0).

R was tested against grids, CP and GA2M tables. The registered follow-up with sparse grids falsified its claim: with sparse grids among the maps, the KAN table won both cells on only 2 of the 8 models with five or more inputs, and no budget was found from which KAN tables win against every table map (Section 5.2). In the registered latency comparisons on split 0 the KAN tables won on all eight, on every board. On gasz7 a degree-6 polynomial was the most accurate model of all (Section 7). The rule we recommend therefore starts with a polynomial and then depends on the limiting constraint:

1. Try a low-degree polynomial.
2. If memory is the constraint and a call may take several times longer, use a fitted, dimension-adaptive sparse grid.
3. If latency is the constraint: with four or fewer inputs, use an anisotropic grid; with five or more inputs and 16 KB or more, a KAN table; at 4 KB, a CP-decomposed table.

The polynomial step, the split by constraint and the 16 KB bound were set after the results and have not been tested by prediction.

| Model | Inputs | Predicted | Split 0 | Split 1 | Split 2 |
| --- | --- | --- | --- | --- | --- |
| gasz7 | 7 | yes | yes | yes | yes |
| ign5 | 5 | yes | yes | yes | yes |
| igrf4 | 4 | no | no | no | no |
| msis_d3 | 3 | no | no | no | no |
| msis_d4 | 4 | no | no | no | no |
| msis_d5 | 5 | yes | no | no | yes |
| msis_d6 | 6 | yes | yes | yes | yes |

Table 5: Does the KAN table win both the 32 and the 128 KB cell? Predictions were recorded before training.

## 7. Where KAN tables show no advantage

**Noisy measured data.** The battery study asked the same question on measurements: the state of charge of an LG 18650HG2 cell from voltage, current, temperature and two moving averages, trained on mixed drive cycles and tested on standard cycles [30]. Every method lands between 1.57 and 2.19 % (Table 6), a grid of $3^5$ values (490 bytes) is as accurate as any KAN table, and the registered criteria failed at all three budgets (0/3). A map of instantaneous values does not see the history of the cell, and that limit, not the representation, sets the error.

| Budget | KAN | Grid | CP | GA2M | int8 MLP | Poly |
|---|---|---|---|---|---|---|
| 2.5 KB | 1.74 | 1.58 | 2.19 | 1.62 | 1.65 | 1.83 |
| 16 KB | 1.57 | 1.58 | 2.19 | 1.62 | 1.65 | 1.83 |
| 70 KB | 1.57 | 1.58 | 2.19 | 1.62 | 1.65 | 1.83 |

Table 6: State-of-charge test RMSE (%) of the model with the lowest validation error within each budget.

**Accuracy per byte.** A fitted sparse grid is more accurate than the KAN table with the same memory on 4–6 of the 8 models with five or more inputs at 128 KB, on 3 at 32 KB, and on all four with fewer inputs at both (Section 5.2). Their advantage there is latency, not accuracy per byte.

**Few inputs.** With four or fewer inputs (tyre4, igrf4, msis_d3, msis_d4) an anisotropic grid is as accurate as a KAN table or more accurate (Table 2), and a sparse grid more accurate still.

**Small budgets.** At 4 KB a CP-decomposed table is as accurate as the KAN table on every model.

**Polynomial targets.** The compressibility factor of natural gas is nearly polynomial in its inputs. A degree-6 polynomial reaches an RMSE of $1.68 \cdot 10^{-5}$ against $2.27 \cdot 10^{-5}$ for the best KAN table, although it takes 17 µs against 2.08 µs on the Cortex-A53. On the symbolic formulas, too, low-degree polynomial targets went to polynomial regression (Section B).

**Structure of the formula.** On new symbolic formulas we registered a rule that predicts KAN wins from the algebraic structure of the formula; it was right on 9/16, no better than chance. A learned rotation of the inputs, meant for the formulas the rule expected KAN tables to lose, won 2/8 of them.

## 8. Limitations

All twelve models are simulators sampled uniformly in a box that includes extreme combinations of inputs; the operating points of a real device may be concentrated where a coarse grid is enough. The errors we reach are small next to the spread of the models’ outputs. Whether more accuracy is of practical use depends on the uncertainty of the physics models themselves, which we do not quantify, so we state the gain as memory and latency at a given error.

The rule was derived and tested by one author on twelve models, and the boundary between four and five inputs rests on few of them. The budgets were 4, 8, 16, 32, 64 and 128 KB, and the 16 KB bound of the recommended rule was set after the results. The fp32 MLPs and the polynomials were not among the registered rival families of the physics studies and are compared descriptively. The sparse grids were timed on split 0 only, on the microcontrollers in the modified basis only, and on our own kernels without hand-written SIMD; against KAN tables on a scalar kernel the gap was 3.3–6.6 times, and a vectorized sparse-grid kernel could narrow it further.

The Cortex-A53 and Cortex-A7 are application cores; the microcontrollers are an ESP32 without SIMD and one Cortex-M4, and energy was not measured. The KAN tables run on our own kernels only, while the MLPs also ran on vendor kernels, so a tuned table kernel could widen the gaps we report.

## 9. Conclusion

Stored as tables, a KAN is the same kind of object as the lookup tables firmware already uses, but it stores one table per edge, so at a fixed width its memory grows linearly with the number of inputs instead of exponentially. On twelve noise-free physics models with five or more inputs and 16 KB or more, KAN tables are more accurate than the grids, CP and GA2M tables of the same size, and they reach the error of the most accurate MLP 21–56 times faster on a Cortex-A53, a gap that falls to 2.1–37 times at the accuracy of the best grid. At 128 KB a fitted sparse grid is more accurate on most of these models, but where it reaches the KAN table’s error it takes 11–24 times as long on a Cortex-A53 and at least three times as long on every board and kernel we timed. Which to use depends on the limiting constraint, latency or memory. With fewer inputs or at 4 KB, an anisotropic grid, a CP-decomposed table or a polynomial is the better choice, and on noisy measured data the representation makes no difference.

## Use of AI tools

An AI assistant (Claude, Anthropic) was used to run the experiments and iterations. All other work is the author’s.

## Code and reproducibility

Code, raw results and the pinned environment: https://github.com/enthropy7/kan-lookup, tag `arxiv-v1`. `nix run` recomputes every verdict and figure from the raw results. The runs used the CUDA build of PyTorch 2.13.0 on the CPU; its CPU build, in the public flake, gave bit-identical results in ten runs of each model family.

# A Per-model results

| Model | A53 | ESP32 RAM | ESP32 flash | M4 flash | KAN | Sparse | CP | MLP |
|---|---|---|---|---|---|---|---|---|
| air density (MSIS) | $20^†$ | $25^†$ | $115^†$ | $29^†$ | 39 [29, 58] | 13 | 41 [31, 62] | 46 |
| gas Z (GERG-2008) | 26 [20, 37] | 39 [31, 55] | 230 [177, 335] | 45 [35, 64] | 15 | 16 | 31 | 76 |
| PV chain | 21 [6.79, 36] | 33 [12, 55] | 160 [24, 322] | 38 [11, 64] | 8.18 | 0.98 | – | 3.61 |
| MSIS, 6 inputs | $21 [20, 21]^†$ | $29 [25, 33]^†$ | $153 [115, 191]^†$ | $33 [29, 38]^†$ | 33 | 5.50 | 36 | 13 |
| PV module power | 56 | 105 | 648 | 123 | 34 [21, 41] | 32 | 47 | 1.87 |
| flame temperature | 36 | 64 | 373 | 73 | 21 | 38 | 24 | 14 |
| ignition delay | 33 [22, 40] | 55 [36, 64] | 325 [211, 392] | 62 [40, 73] | 21 | 8.30 [8.19, 8.48] | – | 85 |
| MSIS, 5 inputs | 25 [22, 31] | 42 [36, 54] | 220 [211, 238] | 43 [40, 48] | 7.15 [5.18, 11] | 3.26 | – | 0.96 |
| tyre Fy/Fz | 21 | 39 | 210 | 43 | 3.13 | 7.97 | – | – |
| geomagnetic $\lvert B\rvert$ | 35 [23, 42] | 59 [39, 70] | 364 [237, 428] | 67 [43, 79] | – | 8.02 | – | – |
| MSIS, 4 inputs | 28 | 38 | 256 | 45 | – | 3.93 [3.93, 3.94] | – | – |
| MSIS, 3 inputs | 41 | 76 | 472 | 86 | – | 6.96 [4.02, 8.44] | – | – |

Table 7: Left: how many times faster the fastest KAN table reaches the error of the most accurate MLP, timed on the faster of our and vendor kernels. Right: how many times less memory each method needs than the best 128 KB anisotropic grid to reach its accuracy (MLP: split 0). Mean [min, max] over data splits; a dash means the target was not reached, † that it was reached on two of three splits.

| Model | Unit | KAN table | | Grid, CP or GA2M | | Sparse grid | |
|---|---|---|---|---|---|---|---|
| | | RMSE | Largest | RMSE | Largest | RMSE | Largest |
| air density (MSIS) | dex | 0.016 | 0.13 | 0.027 | 0.25 | 0.029 | 0.27 |
| gas Z (GERG-2008) | $10^{-5}$ | 3.7 | 71 | 9.0 | 97 | 1.2 | 33 |
| PV chain | W | 0.31 | 7.4 | 0.64 | 14 | 0.98 | 12 |
| MSIS, 6 inputs | dex | 0.013 | 0.10 | 0.020 | 0.17 | 0.016 | 0.19 |
| PV module power | W | 0.024 | 0.39 | 0.066 | 0.85 | 0.0087 | 0.15 |
| flame temperature | K | 0.27 | 5.0 | 0.89 | 21 | 0.25 | 3.9 |
| ignition delay | dex | 0.0019 | 0.055 | 0.0070 | 0.14 | 0.0027 | 0.069 |
| MSIS, 5 inputs | dex | 0.010 | 0.074 | 0.016 | 0.12 | 0.012 | 0.16 |
| tyre Fy/Fz | – | 0.00085 | 0.012 | 0.0010 | 0.018 | 0.00024 | 0.0072 |
| geomagnetic $\lvert B\rvert$ | nT | 21 | 139 | 17 | 122 | 3.3 | 47 |
| MSIS, 4 inputs | dex | 0.0056 | 0.039 | 0.0074 | 0.060 | 0.0040 | 0.051 |
| MSIS, 3 inputs | dex | 0.00093 | 0.0067 | 0.0011 | 0.017 | 0.00024 | 0.0074 |

Table 8: Test error of the models chosen at 32 KB on split 0, in the output’s units: RMSE and largest absolute error over the 12 000 test points, which is a statistic of the sample and not a bound over the input box; networks: mean of two seeds. dex: units of $\log_{10}$, where 0.01 dex is 2.3 %; gas Z in units of $10^{-5}$.

# B Symbolic formulas

Before the physics models, five registered studies compared KAN tables with int8 and fp32 MLPs, gradient-boosted trees and polynomials on five noise-free formulas, two from the KAN paper [1] and three from AI Feynman [31], and on five UCI regression sets, with five folds. A task counted for the KAN table if, on the Cortex-A53, it reached the error of the best rival at a quarter of its latency or memory, or reached half its error without being slower.

- Against int8 MLPs the KAN table won 9/10 tasks; against the best of all rivals 7/10, including 5/5 formulas.
- With SiLU and tanh MLPs added it still won 4/5 formulas, but after five times longer training of the most accurate shapes only 3/5.
- With 128- and 256-point tables and new seeds it won 4/5 formulas again. The 256-point table stayed within 1.5× of its fp32 model on 3/5 only: hidden values outside the training range were clipped.
- With a 5 % margin on the hidden ranges the table stayed within 1.2× of its fp32 model on 5/5 formulas and was never more than 5 % worse than without the margin (10/10 tasks).
- On 16 new formulas, a rule predicting KAN wins from the algebraic structure was right on 9/16, and a learned rotation of the inputs won 2/8 of the formulas it targeted.

# C Registrations and deviations

For every study below, the hypotheses, the criteria and the decision each outcome would lead to were recorded before its run. The registration texts are in `studies/` of the code repository. The ESP32 measurement was descriptive and had no criteria.

| Study | Registered | Deviations |
|---|---|---|
| Regression | 2026-09-25 | Interpolated tables added after trial runs on one fold; faster MLP kernels before any timing. |
| Strong MLPs | 2026-09-25 | SiLU and tanh MLPs were timed with the ReLU kernel, as registered; later studies kept this until every shape was re-timed with real activations, which changed 2 of 1166 verdicts. |
| Fine tables | 2026-09-25 | Table sizes chosen after the previous result, hence new seeds. |
| Range margin | 2026-09-25 | Margin chosen after a diagnosis on three models, hence new seeds. |
| Structure rule | 2026-09-25 | None. |
| Battery maps | 2026-09-26 | First run killed out of memory after 48 unseen rows; restarted with chunked evaluation that gives identical tables. |
| PV maps | 2026-09-26 | None. |
| Physics maps | 2026-09-26 | First run crashed after 156 rows (CUDA initialized before forking); rerun on the CPU. The registration misquoted the pipeline check (4–28× instead of 2.9–28×). |
| Input rule | 2026-09-26 | The first analysis compared $\rho = 0.8999\ldots$ with 0.9 in floating point; $\rho$ is exactly 0.9 and is now rounded. |
| Data splits | 2026-09-26 | None. |
| Vendor kernels | 2026-09-27 | XNNPACK built on the board with GCC; esp-dsp’s matrix-vector product timed besides the registered dot product; int8 activation tables of 256 entries; the first ESP32 run was stopped early after an all-zero int8 checksum and restarted with a smaller requantization shift. |
| Cortex-M4 | 2026-09-27 | Flashed through a writer in RAM; USB output fixed before any timing was kept; one RAM copy dropped on its checksum. |
| XNNPACK set up once | 2026-09-28 | None. |
| CMSIS as shipped | 2026-09-28 | None. |
| Sparse grids, budgets | 2026-09-28 | Timed with a separate program. |
| Accuracy vs latency | 2026-09-28 | Kernel with a plan built at start-up. |
| Every board, tuned kernel | 2026-09-28 | Specs sent over USB (Cortex-M4) or compiled in (ESP32); sparse-grid code at -O3 there. The first Cortex-M4 run stopped on a bus fault when a plan did not fit in RAM beside a grid; rerun with allocations checked, 87 of 308 grids have no RAM time. Two kernel variants dropped as slower. |
| Worst-case error | 2026-09-28 | None. |